\documentclass[sigconf,nonacm]{acmart}

\usepackage{booktabs}
\usepackage{amsmath}
\usepackage{graphicx}
\usepackage{microtype}
\title{SphereRoute-Nano: Deploying a 63.5\,MiB CPU-Native Hypersphere Router for Edge Routing and Local Wiki Retrieval}

\author{Wei Zhang}
\affiliation{\institution{Independent Researcher}\country{China}}

\begin{abstract}
Edge agent workbenches and local-first knowledge tools must route incoming user requests across dynamic workflow menus, guard out-of-distribution (OOD) inputs, and support hybrid document recall under tight CPU latency and memory budgets. Autoregressive small language models (0.8B--2B) and single-pass causal-LM routers (e.g., an 800M \texttt{Q5\_K\_M} model occupying 568.3\,MiB) incur 2.3\,s median CPU latency because they cross-encode the full candidate schema on every turn. Meanwhile, standard multilingual embedding runtimes suffer hidden memory bloat: loading an unpruned 250k-token SentencePiece \texttt{tokenizer.json} alone consumes \textbf{278.3\,MiB} of process RSS.

We present the design, accuracy--efficiency boundaries, and controlled host-CPU serving telemetry of \textbf{SphereRoute-Nano}, a CPU-native bilingual (EN+ZH) hypersphere router built from a vocabulary-pruned \texttt{multilingual-e5-small} backbone (100,213 kept tokens), five core \texttt{Q8\_0} prototype-routed residual MLP heads (\texttt{ProtoMoE}, 4.47\,MiB) plus an optional sixth financial head (+0.89\,MiB; \textbf{62.64\,MiB} Pure-Neural / \textbf{63.53\,MiB} full \texttt{Q8\_0}), and a cosine \texttt{MenuFamiliarityGate} ($\theta_{\text{fam}}=0.99$) that bypasses task-specific heads on unseen menus. For low-RSS CPU microservices, we also package a \texttt{Q4} ONNX bundle (\texttt{backbone\_wasm\_q4.onnx} 29.95\,MiB + \texttt{heads.onnx} 21.14\,MiB + pruned tokenizer 3.39\,MiB = \textbf{54.48\,MiB}). Rather than claiming state-of-the-art accuracy over 1\,GiB-class encoders, we characterize the operational envelope across three pillars:
\textbf{(1)~Routing Accuracy Boundaries (\texttt{Q8\_0}):} Across a 10-suite benchmark (24,245 items) plus 600 unseen OOD items, Pure-Neural \texttt{Q8\_0} \texttt{Nano} reaches \textbf{80.50\%} micro / \textbf{64.43\%} macro (vs.\ 82.38--82.82\% / 68.48--69.98\% for 17$\times$-larger same-data supervised \texttt{bge-m3} and \texttt{mE5-large} BF16 baselines) and \textbf{70.33\%} unseen OOD accuracy; optional \texttt{+Sym+FPB} add-ons lift \texttt{Nano} to \textbf{81.89\%} micro / \textbf{69.86\%} macro.
\textbf{(2)~Controlled Host-CPU Serving Telemetry (\texttt{Q4} ONNX):} Vocabulary pruning cuts tokenizer RSS by \textbf{73.8\%} (+251.5 $\to$ +65.9\,MiB) and startup time by \textbf{3.47$\times$} (839.6 $\to$ 242.1\,ms), enabling a complete \texttt{Nano Q4} router process (pruned tokenizer + \texttt{backbone\_wasm\_q4.onnx} + \texttt{heads.onnx} + prototypes) in \textbf{183.5\,MiB RSS}---94.9\,MiB less RAM than loading the unpruned tokenizer alone. Offline prototype caching yields near-constant latency over $K{=}2 \to 255$ options (27.04 $\to$ 27.09\,ms P50) in a synthetic-prototype microbenchmark, and 1--8 concurrent client threads sharing intra-op-1 ONNX sessions reach \textbf{95.3\,QPS} (7.39$\times$ scaling, \textbf{97.5--99.7\%} $<$100\,ms single-burst; 12.23--39.03\,ms single-stream P50; 3,567\,QPS on A100).
\textbf{(3)~Downstream Local Wiki/RAG Retrieval (\texttt{Q4} ONNX):} Reusing the same 29.95\,MiB \texttt{Q4} backbone in a SAG-inspired \texttt{BM25 + RRF ($k{=}60$)} recipe yields directionally positive nDCG@10 gains over lexical BM25 on BEIR \texttt{SciFact} (0.6644 $\to$ 0.6820, +0.0176, $p{=}0.125$ n.s., R@50 92.0\%) and statistically significant gains on BEIR \texttt{NFCorpus} (0.3108 $\to$ 0.3286, +0.0178, $p{=}0.0074$) and C-MTEB \texttt{MMarco-ZH} (0.7586 $\to$ 0.8886 dense / 0.8457 RRF, $p{=}0.0001$), with bit-exact \texttt{heads.onnx} OOD passthrough ($\max|\Delta|{=}0.0$) and 0.7630 AUROC on 600-query \texttt{SciFact} leave-gold-out abstention. We conclude with four engineering lessons and an exploratory \texttt{Nano-C} $\to$ 9B cascade diagnostic.
\end{abstract}


\begin{document}
\maketitle

\section{Introduction}

Local agent workbenches, desktop copilots, and privacy-preserving personal knowledge bases share a common systems bottleneck: before invoking a heavy generative model or querying a local wiki, the runtime must route incoming user requests across dynamic workflow menus, detect hallucinations or abstention cases, and handle out-of-distribution (OOD) inputs within tens of milliseconds on CPU. Shipping private enterprise or personal documents to cloud APIs is often prohibited, yet deploying 1\,GiB-class dense encoders or generative small language models (SLMs) on consumer laptops and edge microservices creates severe latency and memory pressure.

Two widely adopted approaches struggle under edge CPU constraints. First, generative 0.8B--2B SLMs incur multi-second decoding latency and, when inserted unconditionally as upstream query rewriters, introduce paraphrase errors that degrade downstream routing. Second, single-pass causal-LM decision routers (such as an 800M \texttt{Q5\_K\_M} model occupying 568.3\,MiB) eliminate autoregressive decoding but still cross-encode the entire candidate menu on every request over a 248K vocabulary, resulting in \textbf{2,308.9\,ms} median CPU latency on a desktop Xeon processor. Third, even compact multilingual bi-encoders harbor a rarely reported production memory hazard: loading the standard 250k-token SentencePiece \texttt{tokenizer.json} in Python/Rust runtimes allocates \textbf{278.2\,MiB} of process resident set size (RSS)---more memory than the quantized neural backbone itself.

This applied systems paper documents the architecture, accuracy--efficiency boundaries, controlled host-CPU serving telemetry, and downstream local-first retrieval of \textbf{SphereRoute-Nano} (\textbf{62.64\,MiB} Pure-Neural / \textbf{63.53\,MiB} full \texttt{Q8\_0}; \textbf{54.48\,MiB} \texttt{Q4} ONNX router bundle). Rather than claiming universal accuracy superiority over 1\,GiB-class encoders, we focus on the engineering questions that govern edge deployment: \emph{how much routing and local RAG utility can a single compact CPU-native model deliver, what hidden systems bottlenecks emerge in host-CPU serving, and exactly where do its reasoning boundaries require escalation to a larger LLM?}

Our contributions span four operational dimensions:
\begin{enumerate}\setlength{\itemsep}{2pt}
  \item \textbf{62.64--63.53\,MiB CPU-Native Hypersphere Router:} We combine offline-cached hypersphere menu prototypes, script-scoped EN+ZH vocabulary pruning on \texttt{multilingual-e5-small} (250,037 $\to$ 100,213 tokens, 58.17\,MiB \texttt{Q8\_0} / 29.95\,MiB \texttt{Q4} ONNX), five core \texttt{Q8\_0} residual \texttt{ProtoMoE} heads (4.47\,MiB; +0.89\,MiB optional financial head), and a calibrated \texttt{MenuFamiliarityGate} ($\theta_{\text{fam}}=0.99$). On desktop Xeon CPU, \texttt{Nano} achieves \textbf{12.23--39.03\,ms} single-stream P50 latency (59$\times$--189$\times$ faster than an 800M causal-LM router) and \textbf{3,567.4\,QPS} on A100-80GB.
  \item \textbf{Controlled Host-CPU Serving Telemetry (\texttt{Q4} ONNX):} Using isolated fresh-subprocess RSS profiling and concurrent client-thread load testing on ONNX Runtime, we show that vocabulary pruning cuts tokenizer RSS by \textbf{73.8\%} (+251.51 $\to$ +65.92\,MiB) and cold-start time by \textbf{3.47$\times$} (839.6 $\to$ 242.1\,ms), keeping a complete \texttt{Nano Q4} router process (pruned tokenizer + \texttt{backbone\_wasm\_q4.onnx} + \texttt{heads.onnx} + prototypes) at \textbf{183.46\,MiB RSS}. Offline prototype caching yields near-constant latency over $K{=}2 \to 255$ candidates (27.04 $\to$ 27.09\,ms P50), and 1--8 concurrent client threads sharing intra-op-1 ONNX sessions scale 7.39$\times$ (\textbf{12.9 $\to$ 95.3\,QPS}) with \textbf{97.50--99.69\%} of single-burst requests under 100\,ms.
  \item \textbf{Transparent Accuracy Boundaries \& Exploratory Cascade:} Across 24,245 items in 10 routing/NLI suites plus 600 unseen OOD items, we benchmark Pure-Neural \texttt{Nano} (80.50\% micro / 64.43\% macro) and \texttt{+Sym+FPB} (81.89\% / 69.86\%) against four same-data supervised 560M--568M BF16 baselines (1,068--1,083\,MiB, 82.38--82.82\% micro / 68.48--69.98\% macro), and diagnose a retrained BF16/FP32 calibration probe (\texttt{Nano-C} $\to$ \texttt{Qwen3.5-9B}, 3,286 uncapped calls) that exposes both OOD call savings (14.6$\times$ at $\tau{=}0.50$) and suite-level failure modes (\texttt{BBH} $-$4.51\,pp under a non-reasoning teacher).
  \item \textbf{SAG-Inspired Local Wiki/RAG Hybrid Retrieval:} Motivated by local-first retrieval pipelines such as SAG~\cite{wu2026sag}, SAG2~\cite{wu2026sag2}, and SAG-Wiki~\cite{zleap2026sagwiki}, we demonstrate that the exact same 29.95\,MiB \texttt{Q4} ONNX backbone doubles as a zero-extra-footprint dense retriever when fused with lexical BM25 via Reciprocal Rank Fusion ($k{=}60$), lifting nDCG@10 on BEIR \texttt{SciFact} (0.6644 $\to$ 0.6820), BEIR \texttt{NFCorpus} (0.3108 $\to$ 0.3286, $p{=}0.0074$), and C-MTEB \texttt{MMarco-ZH} (0.7586 $\to$ 0.8457 RRF / 0.8886 dense, $p{=}0.0001$), with exact \texttt{heads.onnx} OOD passthrough ($\max|\Delta|{=}0.0$) and 600-query \texttt{SciFact} leave-gold-out abstention analysis.
\end{enumerate}

\section{Related Work}

\paragraph{Dense Bi-Encoders and Vocabulary Compression.}
Siamese bi-encoders~\cite{reimers2019sbert,wang2024me5,chen2024bgem3} decouple query and candidate encoding so that label descriptions or corpus passages can be indexed offline on the unit hypersphere. Multilingual encoders such as \texttt{multilingual-e5-small}~\cite{wang2024me5} achieve strong cross-lingual transfer across 100 languages, but their 250k-token SentencePiece embedding tables account for the majority of both disk footprint and runtime tokenizer RAM. Prior vocabulary trimming work~\cite{ushio2023vocabtrim} removes unused subwords for target languages; we apply script-scoped EN+ZH pruning coupled with \texttt{Q8\_0}/\texttt{Q4} quantization and measure its direct impact on isolated serving-process RSS and cold-start latency.

\paragraph{LLM Routing and Selective Cascading.}
Cloud LLM routing systems---including FrugalGPT~\cite{chen2023frugalgpt}, RouteLLM~\cite{ong2024routellm}, and AutoMix~\cite{aggarwal2024automix}---optimize API cost by routing queries between small and large cloud models using learned scorers or self-verification. These frameworks typically assume GPU-hosted routers or cross-encoding classifiers. Our focus is the complementary sub-65\,MiB CPU-native regime, where routing must run locally in tens of milliseconds without GPU acceleration and must fail safely when users introduce unseen label menus.

\paragraph{Local-First Knowledge Bases and Hybrid Retrieval.}
Recent local-first retrieval architectures such as SAG~\cite{wu2026sag}, SAG2~\cite{wu2026sag2}, and SAG-Wiki~\cite{zleap2026sagwiki} advocate pairing lexical BM25 indexing with lightweight local decision or embedding models to eliminate heavy cloud vector databases on personal machines. Building on this local-first philosophy, we show how a single deployed 29.95\,MiB \texttt{Q4} ONNX router backbone can serve both workflow routing and hybrid \texttt{BM25 + Dense RRF}~\cite{cormack2009rrf} retrieval across English and Chinese corpora without loading a second embedding model, while highlighting why standard softmax confidence fails for RAG abstention~\cite{guo2017calibration}.

\section{SphereRoute-Nano Architecture}

\subsection{Factorized Hypersphere Routing}
Given an incoming user query $x$ and a dynamic candidate menu $\mathcal{M} = \{y_1, \dots, y_K\}$ ($K \in [2, 255]$), \texttt{SphereRoute-Nano} encodes all menu descriptions \emph{once offline} into $\ell_2$-normalized prototype vectors $Z_Y \in \mathbb{R}^{K \times d}$ ($d=384$). At request time, a single forward pass of the frozen encoder $f_\theta$ computes the normalized query representation $z_x = \text{norm}(f_\theta(x)) \in \mathbb{S}^{d-1}$. Routing logits are then produced by an $O(Kd)$ inner product against the cached prototype matrix:
\begin{equation}
  p(y \mid x, \mathcal{M}) = \text{softmax}\!\left(\frac{g(z_x)\, Z_Y^\top}{\tau}\right),
\end{equation}
where $g(\cdot)$ is an optional lightweight task adapter and $\tau$ is a calibrated temperature scalar. Because the transformer backbone runs exactly once regardless of menu cardinality $K$, the architecture avoids the $O(K)$ prompt growth and quadratic self-attention cost of causal-LM cross-encoders.

\subsection{Script-Scoped Vocabulary Pruning and Quantization}
The base \texttt{intfloat/multilingual-e5-small}~\cite{wang2024me5} checkpoint ships with a 250,037-token Unigram SentencePiece vocabulary covering 100 scripts, where the token embedding matrix alone dominates memory. For bilingual EN+ZH edge deployments, we filter the vocabulary to English, Chinese (CJK Unified Ideographs and punctuation), ASCII, digits, and special control tokens, retaining exactly \textbf{100,213 tokens (40.1\%)} via a deterministic \texttt{keep\_ids} index map. On English and Chinese inputs, this pruning preserves 100.0\% token coverage and cosine similarity $1.000000$ relative to the unpruned backbone while lifting bilingual \texttt{MASSIVE~1.1} (EN+ZH) accuracy from 46.76\% (EN-only encoder) to \textbf{84.16\%}.

We package the pruned backbone in two deployed quantization formats:
\begin{itemize}\setlength{\itemsep}{1pt}
  \item \textbf{\texttt{Q8\_0} (\texttt{safetensors}, 58.17\,MiB):} Per-group 8-bit quantization for native desktop CPU/GPU and Rust/C++ serving.
  \item \textbf{\texttt{Q4} ONNX (\texttt{backbone\_wasm\_q4.onnx}, 29.95\,MiB):} 4-bit block-quantized ONNX graph paired with a pruned \texttt{tokenizer.json} (3.39\,MiB on disk, down from 16.29\,MiB) for low-RSS Python/Go/Node microservices and browser WebAssembly/WebGPU workers.
\end{itemize}

\subsection{\texttt{ProtoMoE} Residual Heads and \texttt{MenuFamiliarityGate}}
Fine-tuning backbone weights per task destroys zero-shot OOD generalization and breaks multi-tenant sharing of a single cached encoder. Instead, we freeze the 384-dim backbone and attach five core per-row \texttt{Q8\_0} Pre-LN residual MLP heads (\texttt{ProtoMoE}, 4.47\,MiB; total \textbf{62.64\,MiB} Pure-Neural) plus an optional sixth financial head (+0.89\,MiB; 5.36\,MiB across all six heads / \textbf{63.53\,MiB} full, adding 1.11\,ms CPU P50):
\begin{equation}
  g_e(z_x) = \text{norm}\!\left(z_x + \alpha_e \, W_{2,e}\,\text{GELU}\!\left(W_{1,e}\,\text{LN}(z_x)\right)\right).
\end{equation}
Each head $e$ is trained solely on frozen query embeddings with cross-entropy and internal 85/15 train/validation early stopping (zero test leakage), and stores a normalized menu signature vector $u_e \in \mathbb{S}^{d-1}$ computed from the mean embedding of its training menu labels.

At inference time, a deterministic \texttt{MenuFamiliarityGate} computes the maximum cosine alignment between the incoming menu signature $\bar{z}_{\mathcal{M}}$ and all registered head signatures, $s_{\max} = \max_e \langle \bar{z}_{\mathcal{M}}, u_e \rangle$:
\begin{itemize}\setlength{\itemsep}{1pt}
  \item \textbf{Familiar menu ($s_{\max} \ge \theta_{\text{fam}}$):} Route $z_x$ through the matched residual head $g_{e^\star}(z_x)$.
  \item \textbf{Unseen / OOD menu or RAG query ($s_{\max} < \theta_{\text{fam}}$):} Bypass all task heads completely and emit the raw normalized backbone embedding $z_x$ for zero-shot cosine matching or hybrid document retrieval.
\end{itemize}
For multi-expert dispatch without hardcoded task names, a 10.75\,KB MLP meta-router (93.9\,$\mu$s P50) achieves 380/383 (99.2\%) held-out dispatch accuracy.

\subsection{Optional Modular Add-Ons (Reported Separately)}
To keep Pure-Neural routing accuracy transparent and free from hidden heuristics, we report two optional production add-ons in a separate row (\texttt{+Sym+FPB}): (1)~\texttt{+Sym}, a deterministic Python AST evaluator for algorithmic \texttt{BBH} sub-tasks (\texttt{boolean\_expressions} and \texttt{navigate}); and (2)~the optional sixth zero-leakage financial \texttt{ProtoMoE} head (+0.89\,MiB, trained on 5,413 non-overlapping headlines) for \texttt{Financial PhraseBank}.

\section{Experimental Setup}

We evaluate \texttt{SphereRoute-Nano} across four complementary suites covering edge workflow routing, 10-suite classification/reasoning boundaries, live CPU serving telemetry, and downstream local-first Wiki/RAG retrieval:
\begin{itemize}\setlength{\itemsep}{2pt}
  \item \textbf{Study~1 (Chinese Edge Workflow Routing, $n=53$):} Three disjoint suites---\texttt{Real-27}, \texttt{Smoke-11}, and \texttt{LargeMenu-15}---comparing an early 4.75M INT8 scratch prototype (16.66\,MiB, trained on 2,331 synthetic rows) and unconditional 1B/2B generative query rewriters (\texttt{MiniCPM5-1B}, \texttt{Qwen3.5-2B}) against an 800M \texttt{Q5\_K\_M} causal-LM router (568.3\,MiB) on desktop Xeon E5-2696 v4 CPU and RTX~4060 GPU.
  \item \textbf{Study~2 (Curated 10-Suite Benchmark + OOD, $N=24{,}245 + 600$):} Full un-subsampled test splits across AG News~\cite{zhang2015agnews} (7,600), Banking77~\cite{casanueva2020banking77} (3,076), MASSIVE~1.1 EN+ZH~\cite{fitzgerald2023massive} (5,948), DAIR Emotion~\cite{saravia2018dair} (2,000), RAGTruth~\cite{ragtruth2024} (2,700), WinoGrande~\cite{sakaguchi2020winogrande} validation (1,267), a 687-item BBH~\cite{suzgun2022bbh} slice, Financial PhraseBank~\cite{malo2014fpb} (506), JudgeBench~\cite{tan2025judgebench} (350), and an author-curated 111-item multi-step reasoning slice (\texttt{HardRoute-111}), plus 600 unseen OOD items (GLUE-SST2 200, DBpedia-14 200, GLUE-RTE 200).
  \item \textbf{Study~3 (Controlled Host-CPU Serving Telemetry):} Executed on an Intel Xeon E5-2696 v4 (44 logical cores) running ONNX Runtime 1.32.0 with the full \texttt{Q4} ONNX router bundle (\texttt{backbone\_wasm\_q4.onnx} 29.95\,MiB + \texttt{heads.onnx} 21.14\,MiB + pruned tokenizer 3.39\,MiB). Memory RSS is measured in fresh isolated OS subprocesses via \texttt{psutil.Process().memory\_info().rss} to eliminate cross-run allocator caching. Menu scaling ($K \in \{2, 8, 32, 64, 128, 255\}$) uses a synthetic-prototype microbenchmark cycling over 16 EN+ZH queries (20 warmup + 150 timed runs/K at \texttt{seq=64}); concurrent tests sweep 1, 2, 4, and 8 Python client threads sharing intra-op-1 backbone and \texttt{heads.onnx} sessions over a single 320-request burst per level.
  \item \textbf{Study~4 (Downstream SAG-Inspired Local Wiki/RAG Retrieval):} Executed end-to-end with \texttt{run\_wiki\_\allowbreak rag\_eval.py} on three standard retrieval benchmarks---BEIR \texttt{SciFact} (5,183 EN docs / 300 queries), BEIR \texttt{NFCorpus} (3,633 EN docs / 323 queries)~\cite{thakur2021beir}, and C-MTEB \texttt{MMarco-ZH} (5,000 ZH docs / 300 queries)~\cite{xiao2024cmteb}---plus a 600-query real \texttt{SciFact} leave-gold-out abstention diagnostic (1,227 docs) and a 24-document bilingual (EN+ZH) OOD abstention and \texttt{heads.onnx} passthrough check, using the deployed 29.95\,MiB \texttt{Nano Q4} ONNX backbone fused with Okapi BM25 via RRF ($k{=}60$).
\end{itemize}

\paragraph{Same-Data Supervised and External Baselines.}
For apples-to-apples accuracy comparison on the identical training splits (\texttt{AG}, \texttt{B77}, \texttt{MAS}, \texttt{DAIR}, \texttt{RAG}, \texttt{FPB}, and pairwise \texttt{Wino}; zero-shot cosine on \texttt{BBH}/\texttt{Judge}/\texttt{Hard}), we train and evaluate four \textbf{same-data supervised} 560M--568M BF16 baselines on RTX~4060: \texttt{BAAI/bge-m3}~\cite{chen2024bgem3} (1,082.9\,MiB) and \texttt{intfloat/multilingual-e5-large}~\cite{wang2024me5} (1,067.9\,MiB), each with a Linear Probe and a 2-Layer MLP head, alongside their zero-shot baselines and a published external cross-protocol causal-LM reference (\texttt{RefRouter}~\cite{valen2026}: 81.82\% micro / 79.30\% macro).

\section{Routing Accuracy Boundaries and Cascade Diagnostics}

\subsection{Main 10-Suite + OOD Accuracy vs.\ 17$\times$-Larger Baselines}

\begin{table*}[t]
  \centering
  \resizebox{\textwidth}{!}{%
  \begin{tabular}{@{}lcccccccccccccc@{}}
    \toprule
    \textbf{Model / Mode} & \textbf{MiB} & \textbf{Micro} & \textbf{Macro} & \textbf{AG} & \textbf{B77} & \textbf{MAS} & \textbf{DAIR} & \textbf{RAG} & \textbf{BBH} & \textbf{FPB} & \textbf{Wino} & \textbf{Judge} & \textbf{Hard} & \textbf{OOD (600)} \\
    \midrule
    \texttt{RefRouter}~\cite{valen2026} (External cross-protocol) & --- & 81.82 & \textbf{79.30} & 91.00 & 80.30 & 81.70 & 48.00 & \textbf{77.30} & \textbf{94.30} & 77.00 & \textbf{90.70} & \textbf{78.60} & \textbf{74.10} & --- \\
    \midrule
    \texttt{BAAI/bge-m3} (Zero-shot)$^\#$ & 1,083 & 59.33 & 52.08 & 81.26 & 64.76 & 47.11 & 41.70 & 41.22 & 54.44 & 53.75 & 48.38 & 46.29 & 41.90 & 71.17 \\
    \texttt{mE5-large} (Zero-shot)$^\#$ & 1,068 & 60.22 & 51.61 & 84.20 & 59.14 & 50.87 & 48.25 & 35.37 & 47.89 & 51.98 & 49.96 & 46.57 & 41.90 & \textbf{72.50} \\
    \texttt{BAAI/bge-m3} (\textbf{Sup.\ Linear})$^\#$ & 1,083 & 82.38 & 69.53 & 90.37 & \textbf{93.37} & 86.37 & 71.10 & 74.63 & 55.31 & 82.81 & 50.59 & 48.86 & 41.90 & 71.17 \\
    \texttt{BAAI/bge-m3} (\textbf{Sup.\ 2-MLP})$^\#$ & 1,083 & 82.73 & 69.98 & 90.97 & 93.04 & 85.89 & 73.95 & 74.63 & 55.31 & 83.60 & 51.70 & 48.86 & 41.90 & 71.17 \\
    \texttt{mE5-large} (\textbf{Sup.\ Linear})$^\#$ & 1,068 & 82.55 & 68.48 & 92.05 & 92.95 & \textbf{86.62} & 71.35 & 74.04 & 46.87 & 83.00 & 49.49 & 46.57 & 41.90 & \textbf{72.50} \\
    \texttt{mE5-large} (\textbf{Sup.\ 2-MLP})$^\#$ & 1,068 & \textbf{82.82} & 69.03 & 92.24 & 92.78 & 86.11 & \textbf{75.40} & 73.74 & 46.87 & \textbf{84.98} & 49.72 & 46.57 & 41.90 & \textbf{72.50} \\
    \midrule
    \textbf{\texttt{Nano} (Pure Neural, no add-ons)} & \textbf{62.64} & 80.50 & 64.43 & \textbf{92.76} & 91.45 & 84.16 & 74.05 & 63.63 & 50.95 & 46.25 & 49.41 & 57.43 & 34.23 & 70.33$^\dagger$ \\
    \textbf{\texttt{Nano} (Sys-1 \texttt{+Sym+FPB})} & \textbf{63.53} & 81.89 & 69.86 & \textbf{92.76} & 91.45 & 84.16 & 74.05 & 63.63 & 85.88 & 65.61 & 49.41 & 57.43 & 34.23 & 70.33$^\dagger$ \\
    \bottomrule
  \end{tabular}}
  \caption{Curated 10-suite benchmark (24,245 items; $^\#$open baselines over 24,239 items with 105 standard-schema \texttt{HardRoute} items) and 600 unseen OOD items. \texttt{SphereRoute-Nano} accuracy rows are measured on the \texttt{Q8\_0} artifact (62.64--63.53\,MiB, ${\sim}17\times$ smaller on disk than BF16 560M--568M baselines) and reported strictly separated into Pure-Neural and \texttt{+Sym+FPB}. $^\dagger$\texttt{MenuFamiliarityGate} $\theta_{\text{fam}}=0.99$ (422/600, Wilson 95\% CI [66.6, 73.9]).}
  \label{tab:nano_main}
\end{table*}

Table~\ref{tab:nano_main} maps the concrete accuracy boundaries of a sub-65\,MiB router:
\begin{itemize}\setlength{\itemsep}{2pt}
  \item \textbf{High-Utility Edge Regime (Intent and Topic Routing):} On the four large classification suites totaling 76.8\% of all benchmark items, Pure-Neural \texttt{Nano} (62.64\,MiB, 5 core heads) reaches \textbf{92.76\%} on \texttt{AG News} (numerically highest among the 1\,GiB BF16 baselines; the +0.52\,pp gap over \texttt{mE5-large} MLP at 92.24\% is not statistically significant, $z{=}1.23$, $p{=}0.218$), \textbf{91.45\%} on 77-way \texttt{Banking77}, \textbf{84.16\%} on bilingual EN+ZH \texttt{MASSIVE~1.1}, and \textbf{74.05\%} on \texttt{DAIR Emotion}.
  \item \textbf{Explicit Concession vs.\ 17$\times$-Larger BF16 Baselines:} Pure-Neural \texttt{Nano} (80.50\% micro, Wilson 95\% CI [80.00, 80.99] / 64.43\% macro) trails the four 1,068--1,083\,MiB same-data supervised baselines (82.38--82.82\% micro / 68.48--69.98\% macro) by 1.88--2.32\,pp micro ($z{\le}-5.33$, $p{\le}1.0\times 10^{-7}$) and 4.05--5.55\,pp macro, driven mainly by \texttt{RAGTruth} hallucination detection (63.63\% vs.\ 73.7--74.6\%) and zero-shot \texttt{FPB} (46.25\% vs.\ 82.8--85.0\%). Enabling optional \texttt{+Sym+FPB} lifts \texttt{Nano} (63.53\,MiB) to \textbf{81.89\%} micro (CI [81.40, 82.37]; $-$0.84\,pp vs.\ \texttt{bge-m3} MLP, $z{=}-2.42$, $p{=}0.016$) and \textbf{69.86\%} macro---descriptively close to \texttt{bge-m3} MLP macro (69.98\%, $-$0.12\,pp) at ${\sim}17\times$ smaller BF16 disk footprint.
  \item \textbf{Structural Reasoning Ceiling:} Every bi-encoder---both 63.5\,MiB \texttt{Nano} and 1.08\,GiB supervised \texttt{bge-m3}/\allowbreak\texttt{mE5-large}---remains near chance on \texttt{WinoGrande} (49.4--51.7\%), \texttt{JudgeBench} (46.6--57.4\%), and \texttt{HardRoute} (34.2--41.9\%), trailing \texttt{RefRouter} (79.30\% macro) on multi-step reasoning.
\end{itemize}

\subsection{Motivating Study~1 and OOD Gate Sensitivity}

\begin{table}[t]
  \centering
  \resizebox{\columnwidth}{!}{%
  \begin{tabular}{lrrrrr}
    \toprule
    \textbf{Study~1 Pipeline} & \textbf{MiB} & \textbf{Real-27} & \textbf{Smoke-11} & \textbf{Large-15} & \textbf{P50 Lat.} \\
    \midrule
    \texttt{CausalLM-0.8B} (\texttt{Q5\_K\_M}) & 568.3 & \textbf{23/27} & --- & --- & 2,308.9\,ms \\
    4.75M INT8 Prototype (Raw) & \textbf{16.66} & 18/27 & \textbf{8/11} & \textbf{6/15} & \textbf{4.51\,ms} \\
    Uncond.\ Bridge[1B] $\to$ Proto & --- & 18/27 & 5/11 & 4/15 & 88.7+4.7\,ms \\
    Uncond.\ Bridge[2B] $\to$ Proto & --- & 17/27 & 6/11 & 5/15 & 200.6+4.3\,ms \\
    \bottomrule
  \end{tabular}}
  \caption{Study~1 Chinese edge routing ($n=53$). Unconditional generative query rewriters hurt standalone routing accuracy while adding 89--201\,ms GPU latency.}
  \label{tab:study1}
\end{table}

In motivating Study~1 (Table~\ref{tab:study1}), an earlier 4.75M INT8 scratch prototype (16.66\,MiB, 4.51\,ms CPU P50) runs 512$\times$ faster than \texttt{CausalLM-0.8B} (23/27 vs.\ 18/27 on \texttt{Real-27}), while placing an unconditional 1B--2B generative rewriter upstream degrades routing on \texttt{Smoke-11} (8/11 $\to$ 5--6/11) and \texttt{LargeMenu-15} (6/15 $\to$ 4--5/15) and adds 88.7--200.6\,ms GPU latency.

\begin{table}[t]
  \centering
  \resizebox{\columnwidth}{!}{%
  \begin{tabular}{@{}lcccc@{}}
    \toprule
    \textbf{Nano Gate Setting} & \textbf{Familiar $s_{\max}$} & \textbf{OOD $s_{\max}$} & \textbf{$\theta_{\text{fam}}$} & \textbf{OOD-600 Acc.} \\
    \midrule
    Unprotected / Loose gate & $\ge 0.99$ & up to 0.9537 & 0.90 & \emph{DBp 17.0\% (false)} \\
    \textbf{Calibrated gate} & $\ge 0.99$ & 0.848--0.9537 & \textbf{0.99} & \textbf{70.33\% (422/600)} \\
    \bottomrule
  \end{tabular}}
  \caption{\texttt{MenuFamiliarityGate} threshold sensitivity on \texttt{Nano}.}
  \label{tab:gate}
\end{table}

On unseen menus (Table~\ref{tab:gate}), anisotropic cosine similarities in \texttt{mE5-small} reach 0.9537 even for unrelated taxonomies. Setting a loose threshold ($\theta_{\text{fam}}=0.90$) falsely fires supervised heads and drops \texttt{DBpedia-14} to 17.0\%. Raising $\theta_{\text{fam}}$ to \textbf{0.99} cleanly isolates familiar menus ($\ge 0.99$) from OOD-600 ($\le 0.9537$), restoring \textbf{70.33\%} OOD accuracy (422/600, within 0.84\,pp of 17$\times$-larger \texttt{bge-m3}). Because 0.99 was chosen on this observed familiar-vs.-OOD margin rather than a separate OOD validation split, OOD-600 is reported as a threshold-selected diagnostic.

\subsection{Exploratory Uncapped Cascade: \texttt{Nano-C} $\to$ \texttt{Qwen3.5-9B}}
\label{sec:cascade}

To test selective escalation on our pruned backbone, we build an \textbf{exploratory retrained calibration probe (\texttt{Nano-C})} using the exact 100,213-token pruned backbone in \texttt{BF16} with six freshly trained \texttt{FP32} \texttt{PreLNProtoMoE} heads (Sys-1 baseline 81.52\% micro / 67.71\% macro; all Table~\ref{tab:nano_cascade} deltas are measured strictly against \texttt{Nano-C} at $\tau{=}0$). Fitting temperature scaling~\cite{guo2017calibration} ($T_{\text{opt}}=0.90$) on the internal 15\% validation split of the 6 supervised suites cuts 24,239-item ECE-15 by \textbf{27.7\%} ($0.0311 \to 0.0225$) and NLL ($0.5479 \to 0.5408$). Every item with calibrated $p_{\max} < \tau$ is routed without capping to a live local \texttt{Qwen3.5-9B-Q4\_K\_M} server (\texttt{llama.cpp}, \texttt{--reasoning-budget 0}, 301.8\,ms median / 361.7\,ms mean on RTX~4060; 3,286 uncapped calls). The \textbf{Oracle OOD-Only Partition} rows restrict escalation using the known 4-suite OOD indicator (\texttt{BBH}, \texttt{WinoGrande}, \texttt{JudgeBench}, \texttt{HardRoute}) as a post-hoc upper bound rather than a live runtime gate.

\begin{table}[t]
  \centering
  \resizebox{\columnwidth}{!}{%
  \begin{tabular}{@{}lrrrrrrr@{}}
    \toprule
    \textbf{Policy (\texttt{Nano-C}, Uncapped)} & $\tau$ & \textbf{Esc.\ $n$ (\%)} & \textbf{PF (\%)} & \textbf{S2 Strict} & \textbf{Micro} & \textbf{Macro} & \textbf{Mod.\ Lat.} \\
    \midrule
    \texttt{Nano-C} (Sys-1, BF16/FP32) & 0.00 & 0 (0.00\%) & 0.0\% & --- & 81.52\% & 67.71\% & \textbf{20.1\,ms} \\
    \midrule
    All-Suites Uncapped & 0.45 & 714 (2.95\%) & 0.0\% & 34.45\% & 81.61\% & 68.49\% & 30.8\,ms \\
    All-Suites Uncapped & 0.50 & 980 (4.04\%) & 0.0\% & 35.10\% & 81.49\% & 68.39\% & 34.7\,ms \\
    All-Suites Uncapped & 0.55 & 2,547 (10.51\%) & 0.16\% & 46.96\% & 81.67\% & 68.67\% & 58.1\,ms \\
    \midrule
    \textbf{Oracle OOD-Only} & \textbf{0.50} & \textbf{67 (0.28\%)} & \textbf{0.0\%} & 40.30\% & 81.55\% & 68.47\% & \textbf{21.1\,ms} \\
    \textbf{Oracle OOD-Only} & \textbf{0.55} & 1,270 (5.24\%) & 0.24\% & 54.33\% & 81.68\% & 68.66\% & 39.1\,ms \\
    \textbf{Oracle OOD-Only} & \textbf{0.60} & 2,009 (8.29\%) & 0.45\% & \textbf{55.10\%} & \textbf{81.95\%} & \textbf{69.52\%} & 50.1\,ms \\
    \bottomrule
  \end{tabular}}
  \caption{Post-hoc exploratory uncapped cascade on retrained BF16/FP32 \texttt{Nano-C} ($T_{\text{opt}}=0.90$, $N=24{,}239$, 3,286 live \texttt{Qwen3.5-9B} calls). \texttt{PF} = parse-failure rate; strict Micro/Macro at $\tau{=}0.60$ is 81.93\% / 69.41\%. \texttt{Mod.\ Lat.} is modeled weighted latency (20.11\,ms + $\text{esc}\times 361.7$\,ms).}
  \label{tab:nano_cascade}
\end{table}

Table~\ref{tab:nano_cascade} reveals two operational findings:
\begin{itemize}\setlength{\itemsep}{1pt}
  \item \textbf{Call Reduction at Matched $\tau$:} At $\tau{=}0.50$, Oracle OOD-Only escalates \textbf{67 items (0.28\%)} vs.\ 980 for All-Suites (14.6$\times$ fewer calls) at slightly higher accuracy (81.55\%/68.47\% vs.\ 81.49\%/68.39\%); at $\tau{=}0.55$, it uses 2.0$\times$ fewer calls (1,270 vs.\ 2,547) at matched accuracy (within 0.01\,pp).
  \item \textbf{Per-Suite Heterogeneity at $\tau{=}0.60$:} Escalating 2,009 OOD items (8.29\%, 9 parse failures = 0.45\%) lifts \texttt{Nano-C} to \textbf{81.95\%/69.52\%} fallback (+0.43/+1.81\,pp) and \textbf{81.93\%/69.41\%} strict (+0.41/+1.70\,pp) at 50.1\,ms modeled weighted latency. However, gains diverge across suites: \texttt{HardRoute} rises 36.19\% $\to$ 46.67\% (+10.48\,pp), \texttt{WinoGrande} 49.80\% $\to$ 58.80\% (+9.00\,pp), and \texttt{JudgeBench} 43.43\% $\to$ 46.57\% (+3.14\,pp), whereas \texttt{BBH} \emph{drops} 55.60\% $\to$ 51.09\% ($-$4.51\,pp) under a non-reasoning 9B teacher.
\end{itemize}

\section{Controlled Host-CPU Serving Telemetry}
\label{sec:telemetry}

Benchmark accuracy alone does not determine whether a router can run inside a memory-constrained desktop daemon, browser worker, or CPU microservice. In this section, we profile the full \texttt{SphereRoute-Nano} \texttt{Q4} ONNX router bundle (\texttt{backbone\_wasm\_q4.onnx} = 29.95\,MiB, \texttt{heads.onnx} = 21.14\,MiB, pruned \texttt{tokenizer.json} = 3.39\,MiB; total \textbf{54.48\,MiB}) under controlled single-host execution on a desktop Xeon E5-2696 v4 CPU (ONNX Runtime 1.32.0). All routing accuracy rows in Table~\ref{tab:nano_main} are measured on the \texttt{Q8\_0} artifact (62.64--63.53\,MiB); this section and Section~\ref{sec:wiki_rag} profile the \texttt{Q4} ONNX runtime bundle.

\begin{figure*}[t]
  \centering
  \includegraphics[width=\textwidth]{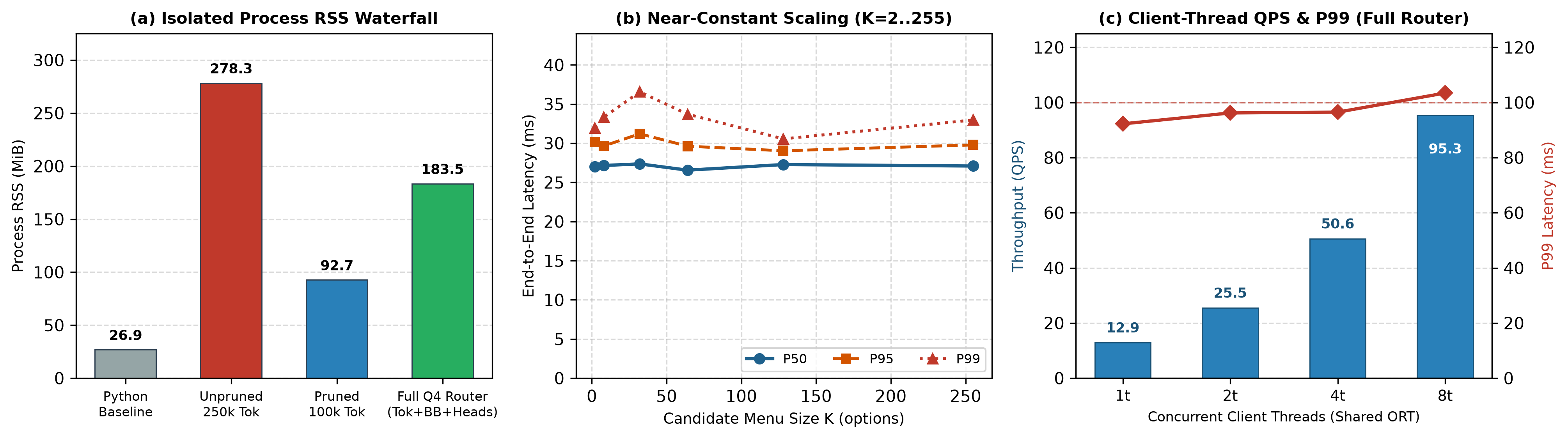}
  \caption{Controlled host-CPU serving telemetry for the full \texttt{SphereRoute-Nano} \texttt{Q4} ONNX router (\texttt{backbone\_wasm\_q4.onnx} + \texttt{heads.onnx} + pruned tokenizer, Xeon E5-2696 v4, ONNX Runtime 1.32.0). \textbf{(a)}~Isolated fresh-subprocess RSS waterfall showing that pruning the 250k tokenizer to 100k EN+ZH tokens cuts tokenizer RSS by 73.8\% (+251.5 $\to$ +65.9\,MiB), keeping the full Q4 router process at 183.5\,MiB---94.9\,MiB below the unpruned tokenizer alone. \textbf{(b)}~Near-constant scaling over $K{=}2 \to 255$ in a synthetic-prototype microbenchmark (16 EN+ZH queries, P50 27.04 $\to$ 27.09\,ms). \textbf{(c)}~Concurrent client-thread throughput (1--8 threads sharing intra-op-1 ORT sessions, full end-to-end router timing, 12.9 $\to$ 95.3\,QPS, 7.39$\times$ scaling).}
  \label{fig:telemetry}
\end{figure*}

\subsection{Isolated Process RSS Waterfall and Cold-Start Time}

\begin{table}[t]
  \centering
  \resizebox{\columnwidth}{!}{%
  \begin{tabular}{@{}lrrrr@{}}
    \toprule
    \textbf{Isolated Subprocess State} & \textbf{Disk (MiB)} & \textbf{RSS (MiB)} & \textbf{$\Delta$RSS (MiB)} & \textbf{Init (ms)} \\
    \midrule
    Python Runtime Baseline & --- & 26.88 & 0.00 & 0.0 \\
    Unpruned 250k \texttt{tokenizer.json} & 16.29 & 278.32 & +251.51 & 839.6 \\
    \textbf{Pruned 100k \texttt{tokenizer.json}} & \textbf{3.39} & \textbf{92.70} & \textbf{+65.92} & \textbf{242.1} \\
    \textbf{Full \texttt{Q4} Router (Tok+BB+Heads)} & \textbf{54.48} & \textbf{183.46} & \textbf{+156.62} & \textbf{1,003.9} \\
    \bottomrule
  \end{tabular}}
  \caption{Isolated fresh-subprocess memory waterfall and cold-start latency on CPU (\texttt{cpu\_serving\_telemetry.json}). Pruning the multilingual tokenizer saves 185.6\,MiB RSS (73.8\%) and 597.5\,ms startup (3.47$\times$).}
  \label{tab:rss_waterfall}
\end{table}

Table~\ref{tab:rss_waterfall} and Figure~\ref{fig:telemetry}(a) expose a critical systems bottleneck in multilingual edge serving: loading the standard unpruned 250k-token \texttt{tokenizer.json} (16.29\,MiB on disk) allocates \textbf{+251.51\,MiB} of heap memory (total RSS 278.32\,MiB) and takes \textbf{839.6\,ms} to parse in an isolated Python process. Pruning to 100,213 EN+ZH tokens shrinks \texttt{tokenizer.json} to \textbf{3.39\,MiB} on disk, cuts tokenizer RSS delta by \textbf{73.8\%} (+65.92\,MiB, total 92.70\,MiB), and accelerates cold-start initialization by \textbf{3.47$\times$} (242.1\,ms). Loading the complete \texttt{Q4} router process---pruned tokenizer, \texttt{backbone\_wasm\_q4.onnx} (29.95\,MiB), \texttt{heads.onnx} (21.14\,MiB containing all 6 \texttt{ProtoMoE} experts and \texttt{MenuFamiliarityGate}), and a $K{=}64$ prototype matrix---takes \textbf{183.46\,MiB RSS} (+156.62\,MiB over bare Python, 1,003.9\,ms cold start), still \textbf{94.9\,MiB less RAM} than loading the unpruned tokenizer alone.

\subsection{Near-Constant Menu Scaling ($K \le 255$) and Stage Breakdown}

\begin{table}[t]
  \centering
  \resizebox{\columnwidth}{!}{%
  \begin{tabular}{@{}rrrrrr@{}}
    \toprule
    \textbf{Menu Size $K$} & \textbf{Mean (ms)} & \textbf{P50 (ms)} & \textbf{P95 (ms)} & \textbf{P99 (ms)} & \textbf{Score ($\mu$s)} \\
    \midrule
    $K = 2$ & 27.39 & 27.04 & 30.16 & 31.94 & 46.1 \\
    $K = 8$ & 27.55 & 27.16 & 29.65 & 33.32 & 45.0 \\
    $K = 32$ & 27.83 & 27.36 & 31.20 & 36.56 & 50.0 \\
    $K = 64$ & 26.92 & 26.56 & 29.62 & 33.71 & 58.9 \\
    $K = 128$ & 27.45 & 27.28 & 29.03 & 30.56 & 70.9 \\
    $K = 255$ & 27.52 & 27.09 & 29.78 & 32.97 & 93.5 \\
    \bottomrule
  \end{tabular}}
  \caption{Controlled synthetic-prototype microbenchmark for menu-cardinality scaling at \texttt{seq=64} (150 timed runs/K cycling over 16 EN+ZH queries with live \texttt{heads.onnx}). Prototype scoring grows as $\Theta(Kd)$ (46.1 $\to$ 93.5\,$\mu$s), leaving end-to-end P50 near-constant across $K{=}2 \to 255$.}
  \label{tab:k_scaling}
\end{table}

Table~\ref{tab:k_scaling} and Figure~\ref{fig:telemetry}(b) evaluate menu-cardinality scaling in a controlled synthetic-prototype microbenchmark (unit-norm random prototypes $Z_Y \in \mathbb{R}^{K \times 384}$, cycling over 16 EN+ZH queries with live \texttt{heads.onnx}). Although prototype scoring scales as $\Theta(Kd)$ (rising from 46.1\,$\mu$s at $K{=}2$ to 93.5\,$\mu$s at $K{=}255$), the backbone dominates end-to-end runtime, leaving P50 near-constant across a 127.5$\times$ menu expansion (\textbf{27.04 $\to$ 27.09\,ms}, P99 31.94 $\to$ 32.97\,ms). A per-stage breakdown at $K{=}64$ confirms this distribution:
\begin{itemize}\setlength{\itemsep}{1pt}
  \item \textbf{Tokenization:} 179.2\,$\mu$s P50 (0.68\% of total latency).
  \item \textbf{\texttt{Q4} ONNX Backbone Forward Pass:} 24.993\,ms P50 (94.3\%).
  \item \textbf{\texttt{heads.onnx} (\texttt{MenuFamiliarityGate} + \texttt{ProtoMoE}):} 1.273\,ms P50 (4.80\%).
  \item \textbf{Prototype Cosine Scoring ($K{=}64$):} 56.7\,$\mu$s P50 (0.21\%; 93.5\,$\mu$s at $K{=}255$).
\end{itemize}
Because \texttt{heads.onnx} and prototype scoring together take under 1.4\,ms, edge routing services can support large user-defined skill menus up to $K{=}255$ without measurable latency growth.

\subsection{Cross-Hardware Latency and Concurrent Client-Thread Serving}

\begin{table}[t]
  \centering
  \resizebox{\columnwidth}{!}{%
  \begin{tabular}{@{}llccc@{}}
    \toprule
    \textbf{Model / Runtime} & \textbf{Hardware} & \textbf{MiB} & \textbf{bs=1 P50 / P95} & \textbf{Peak QPS} \\
    \midrule
    \texttt{CausalLM-0.8B} (\texttt{Q5\_K\_M}) & Xeon CPU & 568.3 & 2,308.9 / ---\,ms & --- \\
    \texttt{Nano} (ONNX, seq=32) & Xeon CPU & \textbf{63.53} & \textbf{12.23} / 16.21\,ms & --- \\
    \texttt{Nano} (ONNX, seq=64) & Xeon CPU & \textbf{63.53} & 20.11 / 24.34\,ms & --- \\
    \texttt{Nano} (ONNX, seq=128) & Xeon CPU & \textbf{63.53} & 39.03 / 42.64\,ms & --- \\
    \texttt{Nano Q4} (8t CPU, full router) & Xeon CPU & \textbf{54.48} & 81.71 / 92.76\,ms & \textbf{95.3} \\
    \midrule
    \texttt{BAAI/bge-m3} (BF16) & RTX~4060 & 1,082.9 & 28.11 / ---\,ms & --- \\
    \texttt{mE5-large} (BF16) & RTX~4060 & 1,067.9 & 30.26 / ---\,ms & --- \\
    \texttt{Nano} (EN+ZH, \texttt{Q8\_0})$^\ddagger$ & A100-80GB & \textbf{63.53} & \textbf{9.35 / 9.79\,ms} & \textbf{3,567.4} \\
    \bottomrule
  \end{tabular}}
  \caption{Cross-hardware latency and throughput. Single-stream Xeon CPU runs (\texttt{desktop\_cpu\_latency.json}, 15 warmup + 50--100 timed runs; \texttt{ProtoMoE} head adds 1.11\,ms) are 59$\times$--189$\times$ faster than \texttt{CausalLM-0.8B}; 8-thread full \texttt{Q4} router reaches 95.3\,QPS. $^\ddagger$A100-80GB throughput (bs=32) is from prior GPU profiling.}
  \label{tab:latency}
\end{table}

\begin{table}[t]
  \centering
  \resizebox{\columnwidth}{!}{%
  \begin{tabular}{@{}rrrrrrr@{}}
    \toprule
    \textbf{Threads} & \textbf{Burst} & \textbf{QPS} & \textbf{P50 (ms)} & \textbf{P95 (ms)} & \textbf{P99 (ms)} & \textbf{$<$100\,ms (1-run)} \\
    \midrule
    1 & 320 & 12.9 & 76.89 & 81.60 & 92.25 & 99.69\% \\
    2 & 320 & 25.5 & 76.30 & 90.08 & 96.21 & 99.38\% \\
    4 & 320 & 50.6 & 76.74 & 89.08 & 96.49 & 99.38\% \\
    8 & 320 & \textbf{95.3} & 81.71 & 92.76 & 103.43 & \textbf{97.50\%} \\
    \bottomrule
  \end{tabular}}
  \caption{Concurrent client-thread CPU serving (1--8 Python threads sharing intra-op-1 \texttt{backbone\_wasm\_q4.onnx} + \texttt{heads.onnx} sessions; single 320-request burst per level; full end-to-end tokenize + backbone + \texttt{heads.onnx} + scoring at $K{=}64$, \texttt{seq=64}).}
  \label{tab:concurrent_sla}
\end{table}

Tables~\ref{tab:latency} and~\ref{tab:concurrent_sla} (and Figure~\ref{fig:telemetry}(c)) report single-stream and concurrent serving behavior. Single-stream Xeon CPU P50 latency ranges from \textbf{12.23\,ms} (\texttt{seq=32}) to \textbf{39.03\,ms} (\texttt{seq=128})---59$\times$ to 189$\times$ faster than \texttt{CausalLM-0.8B} (2,308.9\,ms). Under concurrent load (1--8 client threads sharing intra-op-1 backbone and \texttt{heads.onnx} sessions, timing full end-to-end tokenization, backbone, \texttt{heads.onnx}, and scoring over a single 320-request burst per level), throughput scales \textbf{7.39$\times$} (12.9 $\to$ \textbf{95.3\,QPS}) with P50 76.30--81.71\,ms, P99 92.25--103.43\,ms, and \textbf{97.50--99.69\%} of requests completing under 100\,ms.

\section{Downstream Local-First Wiki/RAG Retrieval (SAG-Inspired Case Study)}
\label{sec:wiki_rag}

A practical advantage of a frozen hypersphere backbone protected by \texttt{MenuFamiliarityGate} is \emph{model consolidation}: an edge workbench that already loads \texttt{SphereRoute-Nano} for request routing does not need to load a separate 400--1,100\,MiB embedding model for local knowledge-base retrieval. Inspired by local-first retrieval pipelines such as SAG~\cite{wu2026sag}, SAG2~\cite{wu2026sag2}, and SAG-Wiki~\cite{zleap2026sagwiki}---which pair lexical BM25 indexing with lightweight local models---we evaluate our released 29.95\,MiB \texttt{Nano Q4} ONNX backbone in a hybrid lexical-plus-dense recall recipe.

\begin{figure*}[t]
  \centering
  \includegraphics[width=\textwidth]{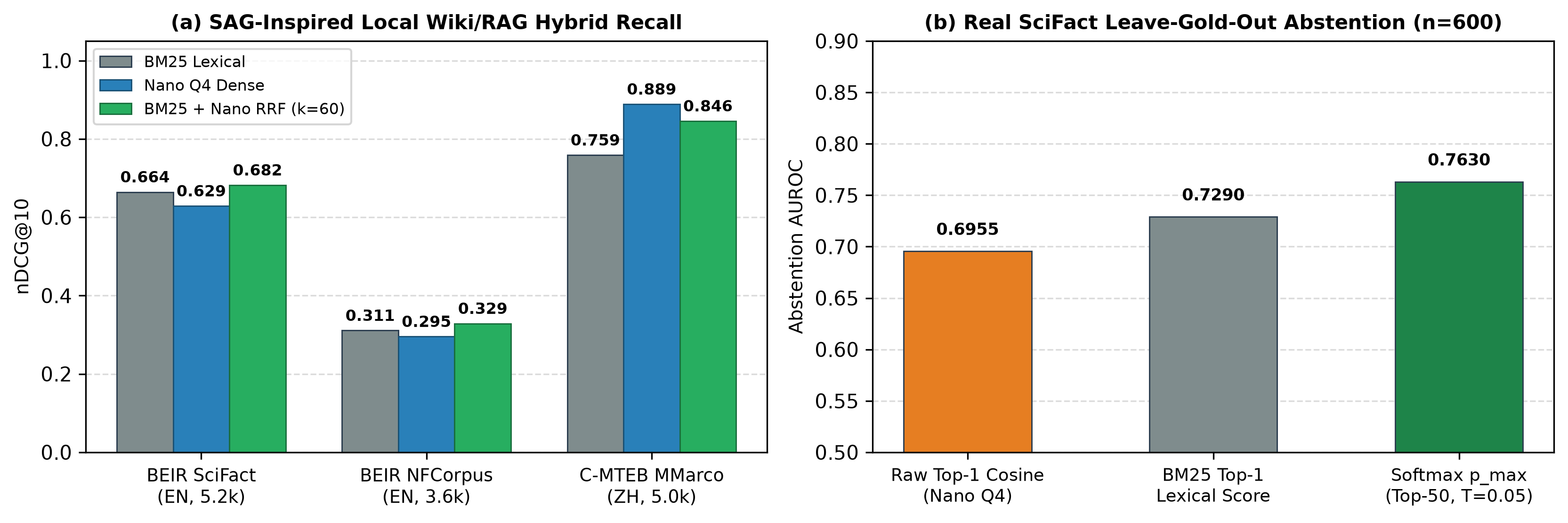}
  \caption{Downstream SAG-inspired local Wiki/RAG retrieval with the deployed 29.95\,MiB \texttt{Nano Q4} ONNX backbone (\texttt{wiki\_rag\_eval.json}). \textbf{(a)}~Hybrid \texttt{BM25 + Nano Q4 RRF ($k{=}60$)} improves nDCG@10 over lexical BM25 on BEIR \texttt{SciFact} (0.6644 $\to$ 0.6820), BEIR \texttt{NFCorpus} (0.3108 $\to$ 0.3286, $p{=}0.0074$), and C-MTEB \texttt{MMarco-ZH} (0.7586 $\to$ 0.8457 RRF / 0.8886 dense, $p{=}0.0001$). \textbf{(b)}~On real 600-query \texttt{SciFact} leave-gold-out abstention (1,227 docs), top-50 softmax $p_{\max}$ ($T{=}0.05$) reaches 0.7630 AUROC, outperforming BM25 (0.7290) and raw top-1 cosine (0.6955).}
  \label{fig:wiki_recall}
\end{figure*}

\subsection{Reproducible Hybrid Recall Recipe}
Our recommended local Wiki/RAG recipe consists of four deterministic steps requiring zero additional model weights:
\begin{enumerate}\setlength{\itemsep}{1pt}
  \item \textbf{Asymmetric E5 Prefixes (\texttt{e5\_asym}):} Prepend \texttt{"query: "} to user queries and \texttt{"passage: "} to indexed wiki chunks (\texttt{max\_len=384}).
  \item \textbf{Bit-Exact OOD Gate Passthrough:} Because wiki retrieval queries have no matching workflow menu signature ($s_{\max} < \theta_{\text{fam}}{=}0.99$), \texttt{heads.onnx} automatically passes the backbone embedding through untouched (verified $\max|z_{\text{out}} - z| = 0.0$ across RAG queries).
  \item \textbf{Reciprocal Rank Fusion (RRF, $k{=}60$):} Fuse Okapi BM25 candidate rankings ($k_1{=}1.5, b{=}0.75$; \texttt{jieba} tokenization for ZH) with \texttt{Nano Q4} dense cosine rankings via $\sum_r (60 + \text{rank}_r(d))^{-1}$~\cite{cormack2009rrf}.
  \item \textbf{Regime-Aware Abstention Gating:} Distinguish \emph{in-domain near-miss} abstention (gold document missing from a homogeneous corpus, where relative top-50 softmax $p_{\max}$ cancels query-length shift) from \emph{out-of-domain} abstention (where raw top-1 cosine directly flags off-topic queries).
\end{enumerate}

\subsection{BEIR, C-MTEB, and Abstention Results}

\begin{table*}[t]
  \centering
  \resizebox{\textwidth}{!}{%
  \begin{tabular}{@{}lcccccc@{}}
    \toprule
    \textbf{Benchmark (Language)} & \textbf{Docs / Queries} & \textbf{BM25 nDCG@10} & \textbf{Nano Q4 Dense} & \textbf{BM25 + Nano RRF} & \textbf{Hybrid R@10 / R@50} & \textbf{$\Delta$ vs.\ BM25 ($p_{\text{perm}}$)} \\
    \midrule
    BEIR \texttt{SciFact} (EN) & 5,183 / 300 & 0.6644 & 0.6287 & \textbf{0.6820} & 0.8102 / \textbf{0.9203} & \textbf{+0.0176} ($p{=}0.125$; $p_W{=}0.064$) \\
    BEIR \texttt{NFCorpus} (EN) & 3,633 / 323 & 0.3108 & 0.2953 & \textbf{0.3286} & 0.1598 / \textbf{0.2325} & \textbf{+0.0178} ($p{=}0.0074$; $p_W{=}0.0007$) \\
    C-MTEB \texttt{MMarco-ZH} (ZH) & 5,000 / 300 & 0.7586 & \textbf{0.8886} & \textbf{0.8457} & 0.9200 / \textbf{0.9550} & \textbf{+0.0872} ($p{=}0.0001$; $p_W{<}10^{-4}$) \\
    \midrule
    \textbf{Abstention Diagnostic} & \textbf{Docs / Queries} & \textbf{BM25 AUROC} & \textbf{Raw Cos AUROC} & \textbf{Softmax $p_{\max}$ AUROC} & \textbf{---} & \textbf{Notes} \\
    \midrule
    \texttt{SciFact} Leave-Gold-Out & 1,227 / 600 & 0.7290 & 0.6955 & \textbf{0.7630} & --- & +0.0340 vs.\ BM25 \\
    Bilingual OOD (toy, 16+16) & 24 / 32 & 0.9805 & \textbf{0.9961} & 1.0000 & --- & $\max|\Delta|_{\text{heads}}{=}0.0$ \\
    \bottomrule
  \end{tabular}}
  \caption{Reproducible local-first Wiki/RAG retrieval results executed with \texttt{run\_wiki\_rag\_eval.py} on the deployed 29.95\,MiB \texttt{Nano Q4} ONNX backbone (\texttt{wiki\_rag\_eval.json}, \texttt{max\_len=384}, RRF $k{=}60$). $p_{\text{perm}}$ is two-sided paired permutation (10,000 draws); $p_W$ is paired Wilcoxon signed-rank. The bottom two rows report abstention AUROC (600-query real \texttt{SciFact} leave-gold-out and 32-query toy bilingual OOD diagnostic).}
  \label{tab:wiki_rag}
\end{table*}

Table~\ref{tab:wiki_rag} and Figure~\ref{fig:wiki_recall} summarize our locally reproduced retrieval evaluation:
\begin{itemize}\setlength{\itemsep}{2pt}
  \item \textbf{Directionally Positive Hybrid Gains (Significant on \texttt{NFCorpus} and \texttt{MMarco-ZH}; \texttt{SciFact} n.s.):} On English scientific claim verification (\texttt{SciFact}, 5,183 docs), \texttt{BM25 + Nano Q4 RRF} is directionally higher than BM25 (0.6644 $\to$ \textbf{0.6820}, +0.0176, Wilcoxon $p{=}0.064$, permutation $p{=}0.125$, not significant) with \textbf{92.03\%} Recall@50. On biomedical retrieval (\texttt{NFCorpus}, 3,633 docs), hybrid RRF reaches \textbf{0.3286} (+0.0178, $p{=}0.0074$, Wilcoxon $p{=}0.0007$). On Chinese passage retrieval (\texttt{MMarco-ZH}, 5,000 docs), \texttt{Nano Q4} dense alone reaches \textbf{0.8886} (+0.1300 over BM25), outperforming both BM25 (0.7586) and hybrid RRF (\textbf{0.8457}, +0.0872 vs.\ BM25, $p{=}0.0001$; \textbf{95.50\%} Recall@50).
  \item \textbf{Regime-Dependent Abstention (Near-Miss vs.\ OOD):} On a real 600-query \texttt{SciFact} leave-gold-out benchmark (1,227 docs; 300 answerable vs.\ 300 gold-masked unanswerable), raw top-1 cosine drops to \textbf{0.6955} AUROC because query length and topic density shift all 50 candidate similarities together, whereas top-50 softmax $p_{\max}$ ($T{=}0.05$) captures relative peak sharpness and reaches \textbf{0.7630} AUROC (+0.0340 over BM25 at 0.7290). Conversely, on completely off-topic OOD queries over a 24-doc EN+ZH personal wiki, both raw top-1 cosine (0.9961) and softmax $p_{\max}$ (1.0000) separate unanswerable queries cleanly.
  \item \textbf{Honest Negative Result on Cross-Lingual EN$\leftrightarrow$ZH Retrieval:} On our 24-doc parallel EN+ZH technical wiki, \texttt{Nano Q4} exhibits strong same-language preference, scoring \textbf{0/8} cross-lingual top-1 recall both raw and after simple per-language corpus mean-centering; cross-lingual local wikis therefore require either translated query expansion or a larger multilingual retriever.
\end{itemize}

\section{Operational Lessons Learned for Edge Deployment}
\label{sec:lessons}

Building, profiling, and auditing \texttt{SphereRoute-Nano} across routing and retrieval workloads surfaced four concrete engineering lessons that transfer directly to other edge NLP systems:

\begin{enumerate}\setlength{\itemsep}{2pt}
  \item \textbf{Audit Tokenizer Heap RSS, Not Just Model Disk Size:} Teams routinely quantize weights from FP16 to Q4 while overlooking the tokenizer. In our isolated subprocess measurements (Table~\ref{tab:rss_waterfall}), an unpruned 250k \texttt{tokenizer.json} consumed 251.5\,MiB of heap RAM---more than $8\times$ the size of the 29.95\,MiB Q4 ONNX neural graph. Script-scoped vocabulary pruning (or flat \texttt{mmap} binary vocabularies in Rust/C++ daemons) is the single highest-leverage memory optimization for multilingual edge services.
  \item \textbf{Respect Anisotropy and Abstention Regime When Designing Gates:} Compact contrastive encoders like \texttt{mE5-small} occupy a narrow cone on $\mathbb{S}^{d-1}$, so unrelated label menus still yield cosine similarities up to 0.954, requiring a tight \texttt{MenuFamiliarityGate} ($\theta_{\text{fam}}=0.99$, Table~\ref{tab:gate}). For RAG abstention (Table~\ref{tab:wiki_rag}), homogeneous in-domain corpora exhibit query-dependent cosine shifts where relative top-50 softmax $p_{\max}$ (0.7630 AUROC) beats raw top-1 cosine (0.6955), whereas off-topic OOD queries are separated cleanly by raw cosine (0.9961).
  \item \textbf{Separate Structural Routing from Multi-Step Reasoning---and Audit the Teacher:} Bi-encoders excel at intent/topic routing and hybrid recall (84--93\% on \texttt{AG}/\texttt{B77}/\texttt{MASSIVE}, 92--98\% R@50 on Wiki/RAG) but hit a hard ceiling on multi-step reasoning. However, escalating blindly to a larger LLM is not monotonically safe: in Table~\ref{tab:nano_cascade}, a non-reasoning 9B teacher improved \texttt{HardRoute} (+10.5\,pp) and \texttt{WinoGrande} (+9.0\,pp) but \emph{regressed} \texttt{BBH} by $-$4.51\,pp. Production cascades should gate escalation by task familiarity and verify teacher competence per domain.
  \item \textbf{Negative Result --- Weight-Space Model Soup Fails on Multi-Seed MLP Heads:} Attempting to average \texttt{ProtoMoE} residual head weights across independent random seeds collapsed \texttt{AG News} validation accuracy from 93.31\% to 77.96\% due to hidden-unit permutation-basin mismatch. When ensembling lightweight adapter heads, output-space logit averaging is strictly safer than weight-space interpolation.
\end{enumerate}

\section{Limitations and Conclusion}

\paragraph{Limitations.}
First, Study~2 is a curated 10-suite classification/NLI proxy benchmark rather than live multi-turn tool execution (\texttt{WinoGrande} is validation; \texttt{BBH} is a 687-item slice; \texttt{HardRoute-111} is author-curated), and Study~3 reports controlled single-host CPU serving benchmarks (with synthetic menu prototypes for $K$-scaling and single-run 320-request concurrency bursts) rather than live multi-user production traffic. Second, Table~\ref{tab:nano_main} routing accuracy is measured on the 62.64--63.53\,MiB \texttt{Q8\_0} artifact (not \texttt{Q4} ONNX), and Pure-Neural \texttt{Nano} (80.50\% micro / 64.43\% macro) trades 1.88--2.32\,pp micro and 4.05--5.55\,pp macro against 1\,GiB-class BF16 supervised encoders while remaining near chance on multi-step reasoning. Third, our Section~\ref{sec:cascade} cascade is a post-hoc exploratory study on a retrained BF16/FP32 probe (\texttt{Nano-C}) using an oracle 4-suite OOD indicator and a non-reasoning 9B teacher (\texttt{--reasoning-budget 0}); evaluating a live runtime $\theta_{\text{fam}}=0.99$ gate directly on the deployed Q8/Q4 ONNX artifact with a reasoning-enabled teacher remains future work.

\paragraph{Conclusion.}
\textbf{SphereRoute-Nano} shows that a compact vocabulary-pruned bi-encoder (\textbf{62.64--63.53\,MiB} \texttt{Q8\_0}; \textbf{54.48\,MiB} \texttt{Q4} ONNX router bundle with \texttt{heads.onnx}) with \texttt{ProtoMoE} residual heads and a calibrated \texttt{MenuFamiliarityGate} ($\theta_{\text{fam}}=0.99$) meets strict edge CPU budgets while serving two core workbench roles: fast near-constant workflow routing (12.23--39.03\,ms single-stream P50; 183.5\,MiB full Q4 router RSS; 95.3\,QPS across 8 concurrent client threads at 97.5--99.7\% $<$100\,ms single-burst) and SAG-inspired hybrid \texttt{BM25 + RRF} local Wiki/RAG retrieval (+0.0176 to +0.0872 nDCG@10 over BM25 across BEIR and C-MTEB, with bit-exact \texttt{heads.onnx} passthrough). By documenting both its verified serving envelope and its exact reasoning, tokenizer-RSS, cross-lingual, and cascade failure boundaries, we provide a reproducible blueprint for sub-100\,MiB CPU-native edge intelligence.

\paragraph{Broader Impact, Reproducibility, and AI Disclosure.}
Running sub-65\,MiB routers and local RAG indices on commodity CPUs reduces inference energy and keeps sensitive documents strictly on-device. Reproducible telemetry and retrieval scripts (\texttt{run\_cpu\_telemetry.py}, \texttt{run\_wiki\_\allowbreak rag\_eval.py}) and verified evaluation JSON logs (\texttt{cpu\_serving\_telemetry.json}, \texttt{wiki\_rag\_eval.json}, \texttt{nano\_table1\_\allowbreak reconciled.json}, baseline and cascade logs) are included in the arXiv ancillary files (\texttt{anc/}); released model weights are hosted at \url{https://huggingface.co/agentex-ai/SonicDecision-Nano}. AI assistants aided with LaTeX editing and evaluation scripting; all benchmarks, telemetry runs, and statistical checks were executed and verified by the authors.

\bibliographystyle{ACM-Reference-Format}

\end{document}